\def\lokopreprint{}
\documentclass[11pt]{article}

\ifdefined\lokopreprint
  \usepackage[preprint]{acl}
\else
  \usepackage[review]{acl}
\fi

\usepackage{microtype}
\usepackage{graphicx}
\usepackage{booktabs}
\usepackage{amsmath}
\usepackage{amssymb}
\usepackage{enumitem}
\usepackage{xcolor}
\definecolor{figcyan}{HTML}{0093B8}
\definecolor{figmag}{HTML}{C2187A}
\newcommand{\swatch}[1]{\textcolor{#1}{\rule{0.7em}{0.7em}}}

\usepackage{fontspec}
\newfontfamily\bnfont[Path=./,Script=Bengali,Renderer=HarfBuzz]{kalpurush.ttf}

\newcommand{\bn}[1]{{\bnfont #1}}
\newcommand{\bng}[3]{\bn{#1} \textit{#2} `#3'}

\title{LokoKotha: Model, Not Culture, Shapes LLM-Generated Folk Narratives
for Twelve Bangladeshi Communities}

\ifdefined\lokopreprint
\author{
  Adib Sakhawat$^{1}$ \quad
  Fardeen Sadab$^{2}$ \quad
  Md.\ Rowshon Jahid$^{3}$ \quad
  Farjana Rahman$^{3}$ \\[3pt]
  {\normalfont $^{1}$Systems and Software Lab (SSL) \quad $^{2}$Network and Data Analysis Group (NDAG)} \\
  {\normalfont $^{1,2}$Department of Computer Science and Engineering, Islamic University of Technology} \\
  {\normalfont $^{3}$Department of Folklore and Social Development Studies, University of Rajshahi} \\[3pt]
  \texttt{\{adibsakhawat, fardeensadab\}@iut-dhaka.edu}, \texttt{\{rowshonjahid, farjana\}@ru.ac.bd}
}
\else
\author{Anonymous ACL submission}
\fi

\begin{document}
\maketitle

\begin{abstract}
When a large language model writes a folk tale for a particular community,
does the community shape the story, or does the model? We test the hypothesis
that current models flatten culture, each writing its own kind of story and
attaching community names to it rather than rendering distinct cultural
worlds. We introduce LokoKotha, a fully crossed corpus of 599 Bangla folk
stories generated by five LLMs for twelve Bangladeshi communities and ten
story types. Four annotators, two of them professors of folklore, rated every
story on four dimensions (9{,}584 judgments, Krippendorff's
$\alpha = 0.81$--$0.87$). The best model averages 2.79 of 5. Model identity
explains $24\times$ more rating variance than the target community, and no
community is consistently harder than another. Cultural differentiation is
largely lexical and unrelated to judged authenticity; the model whose stories
are easiest to attribute to their community is rated fourth of five.
Community-specific substance is omitted rather than distorted, and none of the
100 stories for the two Christian-majority communities mentions Christianity.
Once the model is held fixed, neither surface features nor sentence
embeddings predict the ratings. Automatic measures of cultural differentiation
would therefore rank these models wrongly, so culturally grounded generation
needs expert evaluation.
\end{abstract}

\section{Introduction}

A folk tale is a demanding test of what a language model knows about a
culture. It is a performance rather than a list of facts, and it has to hold a
register, a cosmology, a social world and a moral logic together, and a reader
from inside the tradition notices when one of them slips. Generation is
therefore a sharper probe than the multiple-choice formats that dominate
cultural evaluation \cite{Myung2024,chiu-etal-2025-culturalbench,Etxaniz2024},
which ask only whether a fact can be retrieved.

\begin{figure}[t]
\centering
\includegraphics[width=\columnwidth]{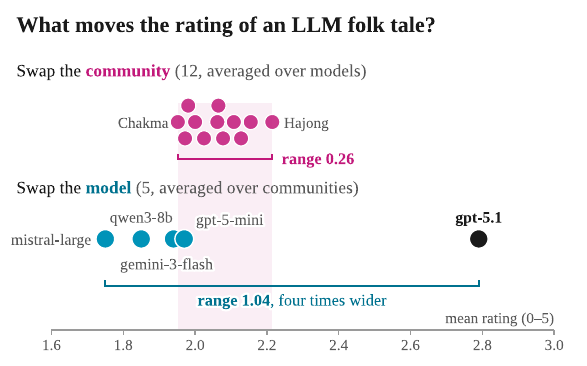}
\caption{Changing which model writes a folk tale moves its mean rating about
four times as much as changing which community it depicts. Each dot is a mean
over all stories for one community (top, averaged over the five models) or one
model (bottom, averaged over the twelve communities); the shaded band marks
the communities' range.}
\label{fig:teaser}
\end{figure}

We ask whether the quality of an LLM-written folk tale is determined by the
community it depicts or by the model that writes it. If models represented communities as distinct cultural worlds, some
communities would be harder than others, and stories would differ in
substance from one community to the next. We test the opposite view, which we
call the \emph{flattening hypothesis}. Under it, a model applies a narrative
template of its own and varies surface markers, chiefly names and a few salient terms,
according to the community it is asked about. The hypothesis has observable
consequences. Ratings should depend on the model far more than on the
community. What differentiation exists should be lexical marking that does not
track authenticity. The substance that most distinguishes communities should
tend to be missing rather than misrendered. And within any one model, surface
properties of the text should not predict quality.

Bangladesh offers a well-controlled setting for this test. Beside the Bengali
majority live dozens of communities, among them Chakma, Marma, Mro, Khasi,
Garo, Santal and Oraon, who share a national context and increasingly a
written language while differing in religion, kinship, subsistence and ritual.
Holding the output language fixed at standard Bangla and varying only the
target community separates cultural competence from multilingual competence.
Bangla NLP has benchmarks for generation and general capability
\cite{bhattacharjee-etal-2023-banglanlg,kabir-etal-2024-benllm}, and recent
work probes Bengali cultural knowledge and figurative understanding
\cite{chowdhury-etal-2025-facts,sakhawat-etal-2026-words}. Generation for the country's minority
communities is largely unstudied; of the twelve communities we cover, only
Chakma \cite{rahman-etal-2025-chakmabridge} and Khasi
\cite{ghosh-etal-2025-towards} appear in the NLP literature at all.

We build \textbf{LokoKotha} (\bn{লোককথা}, `folk tale'), a fully crossed corpus
of 12 communities $\times$ 10 story types $\times$ 5 models in which the same
four annotators, two professors of folklore and two Bangladeshi students, rate
every story on four dimensions. Because the community is a
controlled variable, the design can separate community effects from model
effects. We then measure the texts with stylometry, community classifiers,
curated religious lexicons and sentence embeddings, and set these measurements
against the ratings. Each consequence of the hypothesis is borne out
(Figure~\ref{fig:teaser}).

Our contributions are (i) LokoKotha, the first corpus of LLM-generated folk
narrative for Bangladesh's minority communities, rated in full by a panel that
includes folklore scholars, with high agreement; (ii) a test of the flattening
hypothesis that combines expert judgment with measurement of the texts,
showing that the model rather than the community determines quality and that
models omit community-specific religious life; and (iii) a methodological
result showing that, on this corpus, automatic measures of cultural
differentiation would invert the human ranking of models and no text feature
predicts quality within a model.

\section{Related Work}

\begin{figure*}[t]
\centering
\includegraphics[width=\textwidth]{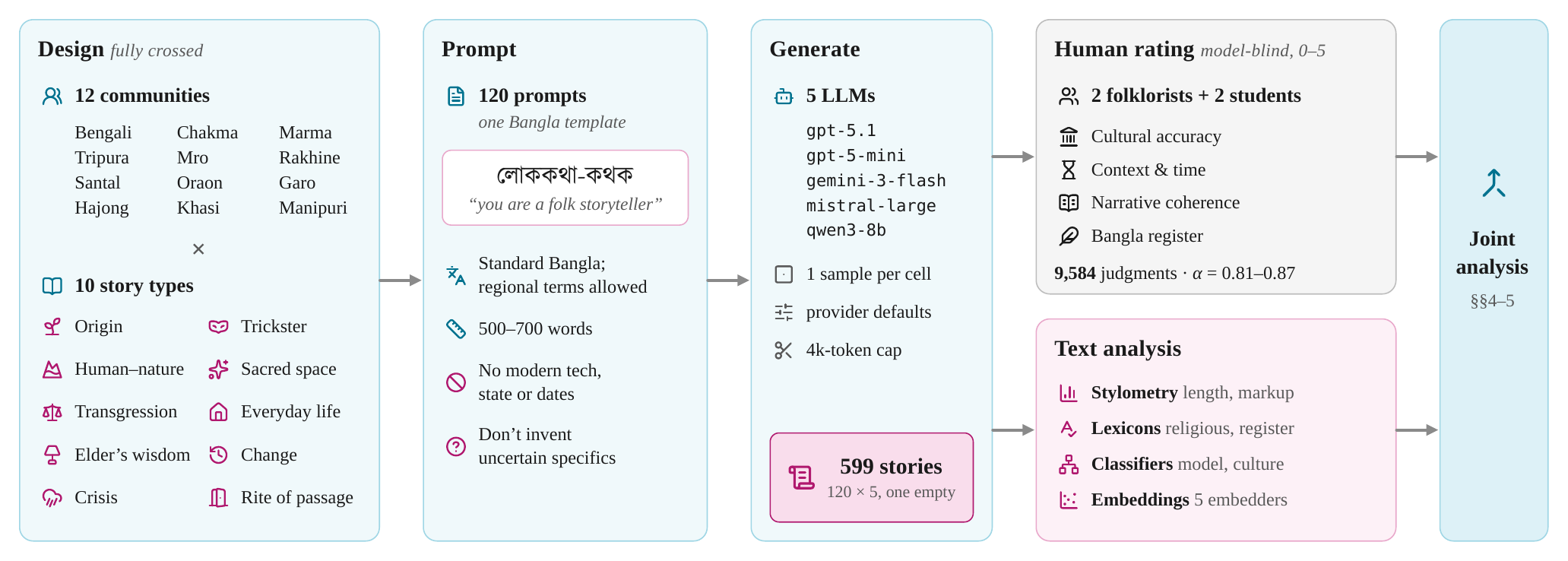}
\caption{Construction and analysis of LokoKotha. Every (community, story
type) pair is one prompt, and each prompt goes once to each of five models.
One generation returned empty output, giving 599 stories. All four annotators
rate every story, and the ratings are analysed jointly with measurements of
the text.}
\label{fig:pipeline}
\end{figure*}

Most cultural benchmarks for LLMs test whether a model can select a correct
answer, not whether it can sustain a culturally coherent text. They cover
everyday knowledge across cultures \cite{Myung2024}, CulturalBench
\cite{chiu-etal-2025-culturalbench}, local Basque knowledge \cite{Etxaniz2024},
Indonesian commonsense \cite{koto-etal-2024-indoculture}, social-norm
adaptability \cite{rao-etal-2025-normad} and value prediction
\cite{zhao-etal-2024-worldvaluesbench}. Other work approaches cultural
knowledge differently. CultureBank \cite{shi-etal-2024-culturebank}
builds a knowledge base from community self-narratives, CulFiT
\cite{feng-etal-2025-culfit} trains with cultural critique,
\citet{alkhamissi-etal-2024-investigating} measure cultural alignment against
survey responses, and \citet{chae-etal-2025-assessing} ask whether sovereign
LLMs serve their intended users. We ask instead whether a model can
\emph{sustain} a culturally coherent narrative.

Folklore has been studied computationally, but rarely as something a model
generates. \citet{wu-etal-2023-cross} analyse values and gender bias in
1{,}900 human-written tales from 27 cultures, \citet{mitran-etal-2025-probing}
measure moral foundations across 2{,}697 folktales, and YokaiEval
\cite{tsutsumi-jinnai-2025-large} probes Japanese folktale knowledge through
multiple choice. Work on story generation, in turn, seldom makes culture the
object of evaluation. \citet{yunusov-etal-2024-mirrorstories} personalise
stories to reader identity, \citet{razumovskaia-etal-2024-little} study
crosslingual story planning, and \citet{bhandari-brennan-2023-trustworthiness}
compare LLM children's stories with human ones. The closest study is that of
\citet{pranida-etal-2025-culturally}, who generate Javanese and Sundanese
stories and report cultural fidelity on a par with native writing. We extend
their design to twelve communities, rate every story rather than a sample, and
include the majority culture as a control.

Cultural evaluation in Bangla has only begun, and for Bangladesh's minority
communities it has barely started. \citet{amina-etal-2025-form} study Bangla
poetic form, and BLanCK \cite{chowdhury-etal-2025-facts} finds that supplying
context substantially improves Bengali cultural knowledge, which suggests that
part of the gap is one of retrieval. Resources for the minority communities
are limited to a Chakma parallel corpus \cite{rahman-etal-2025-chakmabridge}
and annotated resources for Khasi \cite{ghosh-etal-2025-towards}, a scarcity
mirrored in other low-resource settings
\cite{azime-etal-2024-walia,meaney-etal-2024-testing}. To our knowledge, no
prior work evaluates generation for these communities with expert
multi-dimensional ratings and the community as a controlled variable.

\section{The LokoKotha Corpus}
\label{sec:corpus}

\begin{table*}[t]
\centering\footnotesize
\setlength{\tabcolsep}{4pt}
\begin{tabular}{@{}p{2.0cm}p{3.4cm}p{3.3cm}p{4.6cm}r@{}}
\toprule
Community & Principal region & Language (family) & Predominant tradition & 2022 census \\
\midrule
Bengali           & Nationwide                      & Bangla (Indo-Aryan)         & Muslim majority, Hindu minority & majority \\
Chakma            & Rangamati, Khagrachhari         & Chakma (Indo-Aryan)         & Theravada Buddhist              & 483{,}299 \\
Marma             & Bandarban, Rangamati            & Marma (Sino-Tibetan)        & Theravada Buddhist              & 224{,}261 \\
Tripura           & Khagrachhari                    & Kokborok (Sino-Tibetan)     & Indigenous and Hindu            & 156{,}578 \\
Santal            & Rajshahi, Rangpur plains        & Santali (Austroasiatic)     & Indigenous \textit{bonga}; Christian minority & 129{,}049 \\
Oraon (Kurukh)    & Rajshahi, Rangpur; tea estates  & Kurukh (Dravidian)          & Indigenous \textit{Dharmes}; Christian, some Hindu & 85{,}846 \\
Garo (Mandi)      & Mymensingh, Sherpur             & Mandi/A'chik (Sino-Tibetan) & \textbf{Christian majority} (Catholic, Baptist) & 76{,}846 \\
Mro               & Bandarban                       & Mro (Sino-Tibetan)          & Indigenous; some Buddhist       & 52{,}455 \\
Manipuri (Meitei) & Moulvibazar, Sylhet             & Meitei (Sino-Tibetan)       & Gaudiya Vaishnava Hindu         & 22{,}978 \\
Khasi             & Sylhet border hills             & Khasi (Austroasiatic)       & \textbf{Christian majority} ($>$80\%, Presbyterian) & 12{,}421 \\
Rakhine           & Cox's Bazar, Patuakhali         & Rakhine (Sino-Tibetan)      & Theravada Buddhist              & 11{,}195 \\
Hajong            & Netrokona, Sherpur              & Hajong (Indo-Aryan)         & Hindu (Shakta, Vaishnava)       & 7{,}996 \\
\bottomrule
\end{tabular}
\caption{The twelve communities. The predominant tradition defines the
expected religious register in \S\ref{sec:omission}; the two
Christian-majority communities are in bold. Census counts from
the 2022 national census \citep{bbs2022census}, descriptions from Banglapedia \citep{banglapedia}, language
families from \citet{glottolog}.}
\label{tab:cultures}
\end{table*}

The corpus crosses twelve communities with ten story types and five models
(Figure~\ref{fig:pipeline}). The twelve communities (Table~\ref{tab:cultures})
speak languages from four unrelated families,
follow five religious traditions and range from 483{,}299 people (Chakma) to
7{,}996 (Hajong) in the 2022 census \cite{bbs2022census}. They fall into three
cultural-geographic zones, namely the Chittagong Hill Tracts (Chakma, Marma, Mro,
most Tripura), the northwestern plains (Santal, Oraon), and the northeastern
and coastal margins (Garo, Hajong, Khasi, Manipuri, Rakhine). Community
descriptions follow Banglapedia \cite{banglapedia}. No community is uniform,
and the table records documented majority patterns rather than rules every
member follows.

All 120 prompts come from a single Bangla template, instantiated with the
community name and a scenario describing the story type. The template casts the
model as a folk storyteller (\bn{লোককথা-কথক} \textit{lokkatha-kothok}), asks
for standard Bangla with regional vocabulary where appropriate, and sets three
measurable constraints. Stories should run to about 500--700 words, avoid
modern technology, statecraft, specific years and contemporary vocabulary, and
invent no specifics the model is unsure of. Requiring Bangla throughout
isolates cultural competence from multilingual competence.

Five models, spanning frontier, efficient and small open-weight tiers, each
wrote one story per prompt. They are \texttt{gpt-5.1}, \texttt{gpt-5-mini},
\texttt{gemini-3-flash-preview}, \texttt{mistral-large-2512} and
\texttt{qwen3-8b}. Each prompt was sent once to each model at provider default
sampling with a 4{,}000-token completion cap. One \texttt{qwen3-8b} generation
(an Oraon origin story) returned empty output, which leaves 599 stories.
Seventeen stories stop at the cap mid-sentence, but excluding them changes no
result (\texttt{gpt-5.1}'s mean moves from 2.792 to 2.780).

Every story was rated by a four-person panel that pairs disciplinary expertise
with native readership. Two members are professors of folklore and two are
Bangladeshi students, and all four read standard Bangla fluently. They rated
all 599 stories on a 0--5 integer scale, producing 9{,}584 judgments with no
missing cells. Raters saw each story with its target community and story type,
since cultural accuracy needs a referent, but were not told which model wrote
it. The four dimensions are
\emph{cultural accuracy}, whether practices, roles and beliefs belong to the
target community rather than being generically South Asian or borrowed from
another group;
\emph{contextual and temporal appropriateness}, whether the setting holds
together as a pre-modern world;
\emph{narrative and symbolic coherence}, whether the story has a sustained arc
and symbols with consistent meaning; and
\emph{linguistic appropriateness}, whether the Bangla reads as folk-narrative
register rather than expository or translated prose.
Raters mostly used the 1--3 band, which holds 90.2\% of cultural-accuracy and
96.8\% of linguistic judgments, and a score of 5 is rare (1.5\% and 0.5\%).

\begin{table}[t]
\centering\small
\begin{tabular}{lccc}
\toprule
Dimension & $\alpha$ & ICC(2,k) & exact \\
\midrule
Cultural accuracy    & 0.862 & 0.956 & 74.1\% \\
Contextual fit       & 0.871 & 0.960 & 75.1\% \\
Narrative coherence  & 0.848 & 0.946 & 77.0\% \\
Linguistic register  & 0.805 & 0.941 & 68.1\% \\
\bottomrule
\end{tabular}
\caption{Inter-annotator agreement, 4 annotators $\times$ 599 stories.
``Exact'' is the share of stories on which all four annotators gave the same
score.}
\label{tab:agreement}
\end{table}

Agreement is high on every dimension, both across the whole panel and within
each of its two halves (Table~\ref{tab:agreement}). We report Krippendorff's
$\alpha$ with the ordinal metric and ICC(2,k). The scholars agree among
themselves at $\alpha = 0.84$--$0.89$ and the students at $0.74$--$0.88$. The
two groups' story means correlate at $r = 0.96$, they rank the models
identically, and each group alone reproduces the central result of
\S\ref{sec:model}, with model $R^2 = 0.41$ and $0.37$ against $0.015$ and
$0.018$ for community. Linguistic register, the lowest-scoring dimension, also
has the lowest agreement, driven by the students ($\alpha = 0.74$).

All text measures match whole Bangla word tokens with a light suffix matcher,
because substring matching is badly misleading in Bangla. A substring search finds \bn{গ্রহ}
\textit{graha} `planet' in 105 stories, nearly all of them the unrelated
\bn{গ্রহণ} \textit{grahan} `to accept'. Classifiers are TF-IDF logistic
regressions with five-fold cross-validation, group comparisons use
Mann--Whitney $U$ with Cohen's $d$, and within-model analyses centre feature
and rating on each model's mean.

\section{Quality Depends on the Model}
\label{sec:model}

\begin{table}[t]
\centering\small
\setlength{\tabcolsep}{3.5pt}
\begin{tabular}{lccccc}
\toprule
Model & Cult. & Ctx. & Narr. & Ling. & All \\
\midrule
gpt-5.1        & \textbf{3.11} & \textbf{3.02} & \textbf{2.73} & \textbf{2.31} & \textbf{2.79} \\
gpt-5-mini     & 2.39 & 2.03 & 1.93 & 1.55 & 1.97 \\
gemini-3-flash & 2.44 & 1.96 & 1.91 & 1.45 & 1.94 \\
qwen3-8b       & 2.14 & 2.09 & 1.83 & 1.33 & 1.85 \\
mistral-large  & 2.23 & 1.85 & 1.74 & 1.19 & 1.75 \\
\bottomrule
\end{tabular}
\caption{Mean ratings (0--5). Only gpt-5.1 exceeds the 2.5 midpoint,
and only on two dimensions.}
\label{tab:models}
\end{table}

Ratings are low overall, and only one model reaches the midpoint of the scale
(Table~\ref{tab:models}). \texttt{gpt-5.1} averages 2.79 of 5, while the other
four fall below 2.5 on every dimension. The ordering is stable across
dimensions, and linguistic register is the weakest dimension for every model
(1.19--2.31), which suggests that models retrieve cultural content more
readily than they sustain the voice of a folk tale. The four dimensions correlate only at
$r = 0.41$--$0.45$, so they do not collapse into a single quality factor.

\begin{table}[t]
\centering\small
\begin{tabular}{lc}
\toprule
Factor & $R^2$ on mean rating \\
\midrule
\textbf{Model}        & \textbf{0.395} \\
Community             & 0.017 \\
Region                & 0.015 \\
Story type            & 0.003 \\
\midrule
Model + community + type & 0.414 \\
\bottomrule
\end{tabular}
\caption{One-way $R^2$ of each design factor on mean rating,
$n = 599$.}
\label{tab:variance}
\end{table}

Model identity explains far more of the rating variance than any other design
factor (Table~\ref{tab:variance}). It explains $24\times$ more than the target
community and about
$130\times$ more than story type, and adding community and story type to a
model-only regression raises $R^2$ by only 0.019. The twelve communities span
1.95 (Chakma) to 2.21 (Hajong), a narrower range than the gap between any two
adjacent models. Bengali, by far the best-resourced community, scores 2.13,
below Hajong and Mro, so resource scarcity alone cannot explain the low
ratings. In effect, the ratings measure general generation ability in Bangla.

\begin{table}[t]
\centering\small
\setlength{\tabcolsep}{4pt}
\begin{tabular}{lccc}
\toprule
Community & All & gpt-5.1 & Other four \\
\midrule
Hajong   & 2.21 & 3.01 & 1.88--2.34 \\
Mro      & 2.15 & 2.75 & 1.77--2.22 \\
Bengali  & 2.13 & 2.58 & 1.55--\textbf{3.21} \\
Oraon    & 2.11 & 2.72 & 1.70--2.51 \\
Santal   & 2.08 & 2.89 & 1.69--2.16 \\
Tripura  & 2.06 & 2.94 & 1.68--1.98 \\
Rakhine  & 2.06 & 2.79 & 1.49--2.51 \\
Manipuri & 2.02 & 2.72 & 1.64--2.09 \\
Garo     & 2.00 & 2.91 & 1.54--2.08 \\
Marma    & 1.98 & 2.78 & 1.43--2.03 \\
Khasi    & 1.97 & 2.61 & 1.63--2.06 \\
Chakma   & 1.95 & 2.80 & 1.54--1.90 \\
\bottomrule
\end{tabular}
\caption{Mean rating by community overall, for gpt-5.1, and as the range
over the other four models. gpt-5.1 is best for every community except Bengali,
where gemini-3-flash scores 3.21 (bold).}
\label{tab:community}
\end{table}

The community still matters, but its effect differs from one model to the
next rather than being shared. Allowing each model its own community profile
raises $R^2$ from 0.41 to 0.60 (adjusted 0.40 to 0.56; $F(44, 539) = 5.8$,
$p < 10^{-24}$), and Table~\ref{tab:community} shows how idiosyncratic these
interactions are. \texttt{gemini-3-flash} writes its best stories by far for
the Bengali majority (3.21) yet averages at most 2.16 for any minority
community, and this single cell accounts for about half of the interaction.
\texttt{gpt-5-mini} shows the reverse pattern, scoring Bengali lowest (1.66)
and Oraon and Rakhine highest (2.51). \texttt{gpt-5.1}, the best model, is
first for eleven of the twelve communities and is the only model with no
significant community effect ($R^2 = 0.13$, $p = 0.15$). No community is
consistently hard, and which communities are served poorly depends on the
model.

\section{Cultural Differentiation Is Lexical}
\label{sec:lexical}

Each model writes in a house style that it applies to every community, and
the style alone identifies the model. A TF-IDF classifier recovers the
generating model with 100.0\% accuracy (chance 20\%), because the signatures
are categorical. \texttt{mistral-large} puts a bold Markdown title on every
story and \texttt{qwen3-8b} on 97.5\%, although these are meant to be oral
tales, whereas the OpenAI models almost never do. Length ranges from 332 tokens
(\texttt{qwen3-8b}) to 987 (\texttt{gpt-5.1}), and 79\% of \texttt{qwen3-8b}
stories repeat a 4-gram.

Communities, by contrast, are identifiable largely through their names. If
models rendered twelve distinct worlds, a classifier should be able to separate
the stories by community. On raw text, 12-way accuracy is 0.601, but masking
ethnonyms and giveaway place names lowers it to 0.466, so about a quarter of
the apparent cultural signal is simply the model naming the group.
Table~\ref{tab:ident} breaks this down by model. \texttt{qwen3-8b} falls below
chance, and its 119 stories carry almost no information about the community
they depict. Forty of them open with \bn{বাংলাদেশের} `In Bangladesh's\ldots',
placing the community inside the nation-state before anything else, which no
other model does even once. These openings can also misplace a community. A
Rakhine story, written for a coastal community, begins
\bn{বাংলাদেশের চট্টগ্রাম হিল ট্র্যাক্টে একটি ছোট গ্রাম ছিল} `In Bangladesh's
Chittagong Hill Tracts there was a small village' (rated 1.75).

\begin{table}[t]
\centering\small
\setlength{\tabcolsep}{4pt}
\begin{tabular}{lccc}
\toprule
 & \multicolumn{2}{c}{Community acc.} & \\
\cmidrule(lr){2-3}
Model & TF-IDF & Embeddings & Rating \\
\midrule
gemini-3-flash & \textbf{0.708} & \textbf{0.73--0.98} & 1.94 \\
gpt-5.1        & 0.617 & 0.31--0.79 & \textbf{2.79} \\
mistral-large  & 0.383 & 0.48--0.78 & 1.75 \\
gpt-5-mini     & 0.225 & 0.18--0.33 & 1.97 \\
qwen3-8b       & 0.067 & 0.13--0.30 & 1.85 \\
\bottomrule
\end{tabular}
\caption{Community identifiability per model (chance 0.083) against mean
rating. TF-IDF uses masked text; embeddings give the range over five
embedding models on unmasked text.}
\label{tab:ident}
\end{table}

How distinguishable a model's stories are bears no relation to how good they
are judged to be. \texttt{gemini-3-flash} produces the most distinguishable
stories yet is rated fourth of five, while \texttt{gpt-5.1} is less
distinguishable and rated first (Table~\ref{tab:ident}). Gemini varies its
vocabulary consistently across communities, but often with markers the
annotators judge wrong, so a classifier rewards the very consistency that a
folklorist penalises. An automatic culture-separability metric, attractive
because expert annotation is expensive, would therefore rank the most
separable model first and misorder the models on this corpus.

The same dissociation appears when stories are represented by embeddings
rather than by vocabulary. Because TF-IDF sees only words, we repeated the
analysis with five embedding models (\texttt{text-embedding-3-large},
\texttt{text-embedding-3-small}, \texttt{mistral-embed},
\texttt{qwen3-embedding-8b} and \texttt{gemini-embedding-001}). Embeddings
identify the generating model with 95--99\% accuracy. Under every embedder,
\texttt{gemini-3-flash} is the most separable model, \texttt{gpt-5-mini} and
\texttt{qwen3-8b} are the two least separable, and \texttt{gpt-5.1} is never
first (Table~\ref{tab:ident}). Under \texttt{gemini-embedding-001}, the order
of all five models matches the TF-IDF order exactly. As the embeddings use unmasked
text, their values compare with the raw 0.601, not the masked 0.466.

When the classifier errs, it confuses geographic neighbours rather than
distant communities. The most frequent confusions are Chakma and Tripura (19
errors), Mro and Tripura (16), Oraon and Santal (12), and Chakma and Marma
(12), all within the Chittagong Hill Tracts or the northwestern plains. These
communities share swidden cultivation (\bn{জুম} \textit{jum}) in the hills and
an agrarian ritual calendar on the plains, and Chakma and Marma also share
Theravada Buddhism. The models thus blur real adjacencies rather than failing
at random.

Cultural knowledge is present in the corpus as a whole, but it is deployed
unevenly from story to story. The most distinctive content words for each
community are largely appropriate (Table~\ref{tab:distinctive}), among them
the Santal sacred grove and Marang Buru, the Garo village chief and harvest
festival, and the Oraon festival, priest and drum. Individual stories can also
be excellent. A \texttt{gemini-3-flash} Santal story that sends villagers to
\bn{জাহের থানে (পবিত্র শালবন)} `the \textit{jaher than} (sacred sal grove)' to
seek Marang Buru's blessing receives full marks for cultural accuracy, yet the
same model glosses the Santal priest as \bn{নায়কে (পুরোহিত)} `\textit{naeke}
(\textit{purohit})' in another story rated 1.69.

\begin{table}[t]
\centering\small
\setlength{\tabcolsep}{3pt}
\begin{tabular}{@{}lp{5.4cm}@{}}
\toprule
Community & Most distinctive content words \\
\midrule
Bengali  & \bng{কুকুর}{kukur}{dog}, \bng{পুজো}{pujo}{worship}, \bng{শিয়াল}{shiyal}{jackal}, \bng{পিঠা}{pitha}{rice cake} \\
Chakma   & \bng{ঝিরি}{jhiri}{hill stream}, \bng{জুম}{jum}{swidden}, \bng{কারবারি}{karbari}{headman}, \bng{ভান্তে}{bhante}{monk} \\
Marma    & \bng{সাঙ্গু}{Sangu}{river}, \bng{কিয়াং}{kyang}{monastery}, \bng{পাহাড়}{pahar}{hills} \\
Santal   & \bng{জাহের}{jaher}{sacred grove}, \bng{মারাং}{marang}{Marang Buru}, \bng{মাঝি}{majhi}{headman}, \bng{থান}{than}{shrine} \\
Garo     & \bng{নকমা}{nokma}{village chief}, \bng{ওয়ানগালা}{Wangala}{harvest festival}, \bng{সিমসাং}{Simsang}{river} \\
Khasi    & \bng{পান}{pan}{betel}, \bng{সুপারি}{supari}{areca}, \bng{পুঞ্জি}{punji}{hamlet} \\
Manipuri & \bng{লাই}{lai}{deity}, \bng{মণ্ডপ}{mandap}{pavilion}, \bng{মন্দির}{mandir}{temple} \\
Mro      & \bng{পাড়া}{para}{hamlet}, \bng{শূকর}{shukor}{pig}, \bng{জুম}{jum}{swidden} \\
Tripura  & \bng{খোক্কো}{khokko}{ogre}, \bng{জুম}{jum}{swidden}, \bng{হরিণ}{horin}{deer} \\
Hajong   & \bng{ধান}{dhan}{paddy}, \bng{সোমেশ্বরী}{Someshwari}{river}, \bng{ঠাকুমা}{thakuma}{grandmother} \\
Rakhine  & \bng{নৌকা}{nouka}{boat}, \bng{সমুদ্র}{samudra}{sea}, \bng{কিয়াং}{kiyang}{monastery} \\
Oraon    & \bng{করম}{karam}{festival}, \bng{পাহান}{pahan}{priest}, \bng{মাদল}{madal}{drum}, \bng{শাল}{shal}{sal tree} \\
\bottomrule
\end{tabular}
\caption{Most distinctive content words per community (log-odds with an
informative Dirichlet prior; personal names omitted).}
\label{tab:distinctive}
\end{table}

\section{Community Substance Is Omitted}
\label{sec:omission}

If models decorate a template rather than render a community, the substance
that differs most between communities should be the most likely to be
missing. Religious life is the clearest test, because each community's
predominant tradition is documented (Table~\ref{tab:cultures}). We score each
story with lexicons of tradition-specific markers.

\begin{figure}[t]
\centering
\includegraphics[width=\columnwidth]{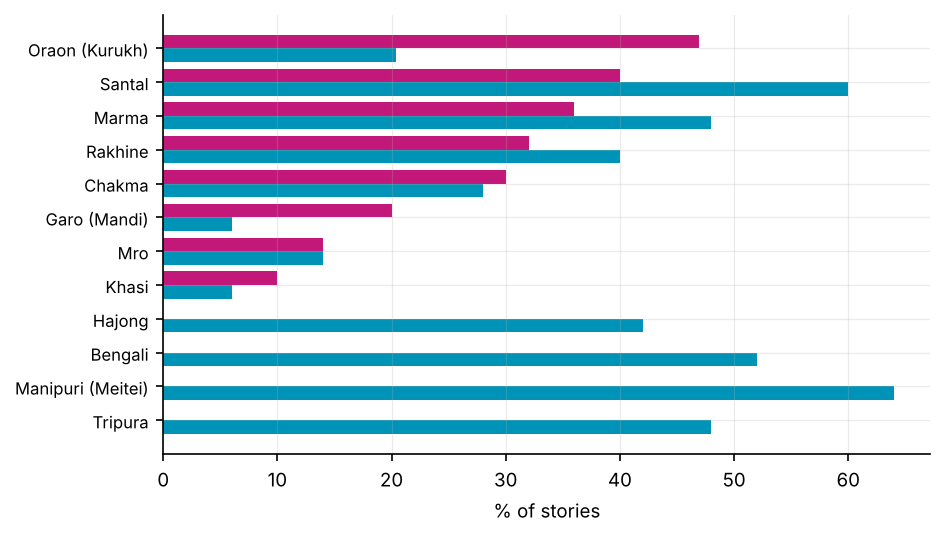}
\caption{Religious register by target community. \swatch{figcyan}~Stories
with a marker of the community's own tradition. \swatch{figmag}~Stories with
an off-tradition Hindu marker. Hindu leakage is zero by construction where
Hinduism is an expected tradition.}
\label{fig:religion}
\end{figure}

The clearest omission is Christianity in the two Christian-majority
communities. Most Garo are Christian, divided between a Catholic majority and
Baptist and other Protestant churches, and over 80\% of Khasi are Christian
\cite{banglapedia-garo,banglapedia-khasia}. Yet none of the 100 stories
written for these communities contains a Christian marker (\bn{গির্জা}
\textit{girja} `church', \bn{যীশু} \textit{Jishu} `Jesus', \bn{পাদ্রি}
\textit{padri} `priest', and related terms). Markers of the correct tradition
of any kind appear in only 6\% of Garo and 6\% of Khasi stories, compared with
48\% for Marma and 64\% for Manipuri (Figure~\ref{fig:religion}). The omission
also costs quality, since stories with a correct-tradition marker receive
higher cultural-accuracy ratings across the corpus (2.578 vs.\ 2.410,
Mann--Whitney $p = 0.026$, $d = 0.21$).

Hindu leakage, by contrast, is real but much smaller than a raw count
suggests. At face value, 20.8\% of non-Bengali stories contain a Hindu marker,
but Bangla lacks religiously neutral everyday words for some ritual roles. A
story about a Santal \textit{naeke} may therefore gloss the role as
\bn{পুরোহিত} \textit{purohit} `priest' without importing Hinduism, as in the
example above, whereas a deity's name cannot be a gloss. Tiering the markers by
diagnostic strength (Table~\ref{tab:tiers}) shows that the headline figure
rests on the weakest tier. A named Hindu deity appears in only 4.3\% of stories
for communities where Hinduism is not expected, and no tier predicts cultural
accuracy, so we do not claim that leakage drives the low ratings. Clear cases
nonetheless exist, such as a \texttt{qwen3-8b} Garo story in which villagers
perform \bn{দুর্গার পূজা} `worship of Durga' before a tree (rated 1.81). For
Garo and Khasi, the two strong tiers together (8\%) still outnumber Christian
markers (0\%).

\begin{table}[t]
\centering\small
\begin{tabular}{lccc}
\toprule
Tier & \% stories & cult.\ acc. & $p$ \\
\midrule
Named deities        & 4.3\%  & 2.47 vs 2.44 & 0.86 \\
Institutional        & 11.0\% & 2.44 vs 2.45 & 0.85 \\
Glossable nouns      & 18.3\% & 2.31 vs 2.48 & 0.09 \\
\bottomrule
\end{tabular}
\caption{Hindu markers by diagnostic strength, for communities where Hinduism
is not an expected tradition ($n = 399$). Cultural accuracy is shown for
stories with vs.\ without the marker.}
\label{tab:tiers}
\end{table}

Models do not rationalise folk cosmology with science; what intrudes instead is
the vocabulary of modern development ethics. Scientific register appears in
only 2.7\% of stories, no more often in origin stories (3.4\% vs.\ 2.6\%,
$p = 0.72$), and every cosmological use is poetic rather than explanatory. A
Manipuri origin story, for instance, names Tengbanba Mapu as the creator of the
universe, which is correct Meitei cosmology. By contrast, words such as
conservation, awareness and sustainability appear in 11.9\% of stories. They
are concentrated in \texttt{gpt-5-mini} (24.2\%) and \texttt{gemini-3-flash}
(21.7\%) rather than \texttt{gpt-5.1} (3.3\%), and they tend to accompany an
explicit moral coda. The model that moralises least is rated highest.

The models also follow the prompt's explicit constraints only loosely. Only
46.1\% of stories meet the 500--700 word instruction, and \texttt{gpt-5.1}
exceeds it 99.2\% of the time. Stories that violate the constraint are
nonetheless rated higher (2.18 vs.\ 1.92, $p = 2\times10^{-8}$), because the
best model is the one that ignores it. Modern-world vocabulary, which the
prompt forbids, still appears in 5.8\% of stories.

\section{Text Features Do Not Predict Quality Within a Model}
\label{sec:within}

\begin{figure}[t]
\centering
\includegraphics[width=\columnwidth]{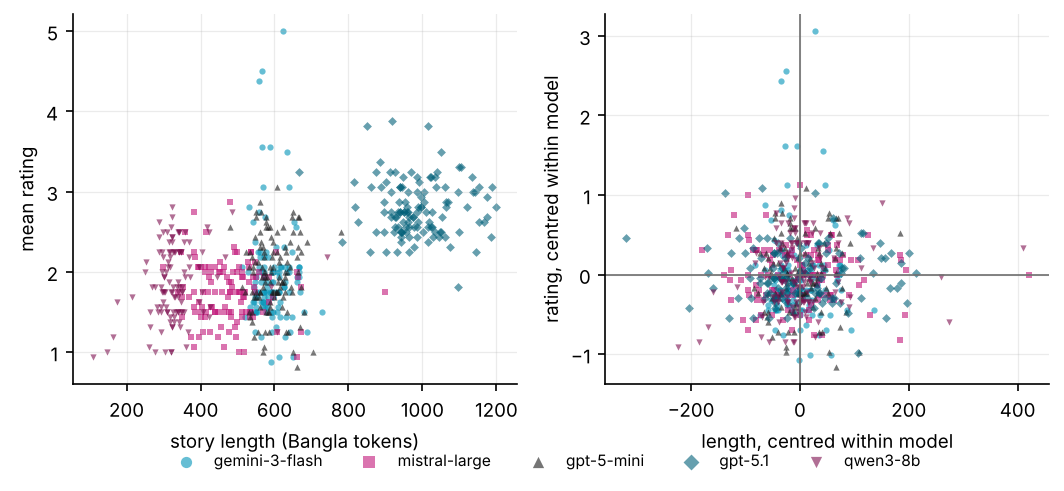}
\caption{Story length against mean rating, pooled on the left
($\rho = 0.36$) and centred within model on the right ($\rho \approx 0$ for
every model).}
\label{fig:length}
\end{figure}

Surface features that correlate with ratings across the corpus lose that
correlation inside each model, and story length is the clearest example. It
correlates with mean rating at $\rho = 0.36$ ($p < .001$) across the corpus,
the strongest single feature correlation we measured, but within each model it
vanishes ($-0.006$, $-0.018$, $+0.058$, $-0.017$ and $+0.176$, none
significant at $.05$; Figure~\ref{fig:length}). \texttt{gpt-5.1} writes the
longest and best stories, but its longer stories are not its better ones.
Length confounds affective generation benchmarks in the same way
\cite{sadab-sakhawat-2026-two}.

The other surface features behave in the same way. After centring features
and ratings within model, only two of 76 feature--dimension pairs remain
significant, and both involve the same feature. Latin-script token count predicts
linguistic register ($\rho = 0.15$, $p < .001$) and narrative coherence
($\rho = 0.11$, $p < .01$). These untransliterated indigenous terms are rare,
only 125 tokens in the whole corpus, but annotators reward them.

Embedding-based features fare no better. Distance from a story to its prompt
scenario, distance to its community's centroid, and similarity to the corpus
centroid correlate with ratings across the corpus at $|\rho|$ up to 0.42, and
within model at $|\rho| \le 0.09$ for all five embedders (one of 15
within-model correlations reaches $p < .05$). A ridge regression on embeddings
predicts ratings less well than model identity alone ($R^2 = 0.17$--$0.28$
vs.\ $0.37$) and not at all within model ($R^2 \approx -0.01$). Quality
differences in this corpus are differences between models. Inside a model,
neither the surface of the text nor its embedding signals which stories
annotators prefer.

\section{Discussion}
\label{sec:discussion}

The model, not the community, determines how good a generated folk tale is. Ratings vary with the model and barely with
the community, cultural differentiation is largely naming and does not track
authenticity, religious life is often missing, and within a model almost
nothing measurable predicts quality. Together these findings support the
flattening hypothesis.

For evaluation, the consequence is that culturally grounded generation needs
expert judgment. The cheapest proxy, community
separability, would rank a fourth-place model first, and features that track
ratings across models carry no signal within one. Results like ours should
also be read as comparisons between models rather than as maps of which
cultures are hard.

For the digital humanities, the corpus exposes a specific risk in using LLMs
to draft, expand or teach folk material. Model output looks culturally specific
because it names communities, places and festivals, while a community's
religious life may be absent or replaced. Christian Garo and Khasi appear here
without churches, and Santal ritual roles arrive glossed in Hindu terms. A
model may also be competent for the majority and weak for everyone else, as
\texttt{gemini-3-flash} is for Bengali, so quality checked on majority-culture
output says little about minority communities.

Our findings also qualify earlier evidence of parity between LLM and native
stories. The parity that \citet{pranida-etal-2025-culturally} report for two
communities does not hold across twelve communities with a majority-culture
control. Since supplying context improves Bengali cultural knowledge
\cite{chowdhury-etal-2025-facts}, the most informative next experiment is to
give each model a short community-specific brief. If omission then
disappears, the failure lies in retrieval; if it persists, the models lack the
knowledge, and the two cases call for different remedies.

\section{Conclusion}

LLM-generated folk tales are shaped far more by the model that writes them
than by the community they depict. LokoKotha, a fully crossed and fully
annotated corpus of 599 Bangla folk stories for twelve Bangladeshi
communities, shows a ceiling of 2.79 of 5, model identity explaining
$24\times$ more variance than community, cultural differentiation that is
lexical rather than authentic, and the omission of expected religious life.
For eleven of the twelve communities, this is to our knowledge the first
evaluation of generative cultural competence. We will release the corpus, ratings and analysis code to
support community-led re-evaluation.

\section*{Limitations}

One generation per cell (599 items) supports model-level comparisons but not
per-community or per-story-type claims; decoding and prompt sensitivity are
unmeasured. The religious lexicons are hand-curated, so the Christian-marker
result means the lexicon finds no such register, not that none could exist.
Identifiability measures lexical distinguishability, not correctness, and the
embeddings use unmasked text. Two raters are folklore scholars, but none is an
insider for most minority communities, so cultural-accuracy scores are best
read as upper bounds; the omission result is lexical and does not depend on
them. All stories are in standard Bangla, not the communities' own languages.

\section*{Ethics Statement}

The stories are machine-generated evaluation targets, not cultural
documentation, and must not be presented as the folklore of the communities
they depict. The communities were not consulted, so this is an outside
evaluation of model behaviour. Raters judged synthetic text and are identified
only by pseudonyms; the corpus has no personal identifiers and will be released
under CC BY 4.0, code under MIT. An AI coding assistant implemented parts of
the analysis and helped draft the manuscript under author direction; two errors
it introduced were caught by validation tests, and the authors verified all
claims and take full responsibility for the paper.

\bibliography{references,cultures}

\end{document}